\documentclass[fleqn,10pt]{JLA_article}

\usepackage[english]{babel}

\usepackage{xcolor}
\definecolor{blue}{rgb}{0,0,0}
\definecolor{revcolor}{rgb}{0,0,0}
\newcommand{\rev}[1]{\textcolor{revcolor}{#1}}

\usepackage{hyperref}
\hypersetup{hidelinks,colorlinks,breaklinks=true,urlcolor=color2,citecolor=color1,linkcolor=color1,bookmarksopen=false,pdftitle={Large Language Model Disagreement Reflects Code Definition Complexity and Human Coding Difficulty},pdfauthor={Vedant Khatri, Elham Tajik, Bahar Shahrokhian, Conrad Borchers}}

\PaperTitle{Large Language Model Disagreement Reflects Code Definition Complexity and Human Coding Difficulty}

\Authors{Vedant Khatri\textsuperscript{1}, Elham Tajik\textsuperscript{2}, Bahar Shahrokhian\textsuperscript{3} and Conrad Borchers\textsuperscript{4}}
\affiliation{Corresponding author \textsuperscript{1}\textit{Email: khatriv1@uci.edu Address: University of California, Irvine, 10272 Adobe Circle, Irvine, CA 92617, USA. ORCID iD: \url{https://orcid.org/0000-0002-4275-0745}}}
\affiliation{\textsuperscript{2}\textit{Email: etajik@albany.edu Address: University at Albany, State University of New York, United States. ORCID iD: \url{https://orcid.org/0009-0007-4716-292X}}}
\affiliation{\textsuperscript{3}\textit{Email: bshahrok@upenn.edu Address: University of Pennsylvania, 3451 Walnut Street, Philadelphia, PA 19104, USA. ORCID iD: \url{https://orcid.org/0000-0002-3737-4714}}}
\affiliation{\textsuperscript{4}\textit{Email: c.borchers@vanderbilt.edu Address: Vanderbilt University, 230 Appleton Place, Nashville, TN 37203, USA. ORCID iD: \url{https://orcid.org/0000-0003-3437-8979}}}


\Submitted{10/11/12}
\Accepted{10/11/12}
\Published{10/11/12}

\Volume{1}
\Number{1}
\Pages{1---10}
\Doi{xxx-xxx-xxx}
\Notesname{Notes for Practice}

\note{\rev{Teams usually learn which codes are hard to apply only after an inter-rater reliability study. Earlier work found that two LLM coders disagree most on those same codes.}}
\note{\rev{\rev{Agents disagree most on codes whose definitions describe more than one indicator.}
 An LLM that revised the codebook based on that disagreement did not reliably improve agreement with human coders.}}
\note{\rev{\rev{Teams can start with simple construct definitions and run two LLM coders on this draft codebook to find the codes that need attention.}
 A human should review each revision and decide when to stop.}}

\Abstract{\textcolor{blue}{\rev{Learning analytics often relies on qualitative coding to identify, scale, and interpret constructs in data. Prior work has shown that disagreement between two large language model agents indicates ambiguity in a codebook.}
 We extend that line of research in three ways. \rev{First, we test the result on a second dataset from a different tutoring setting\rev{, with Qwen 2.5 (7B) and Llama 3.1 (8B) as the two agents}. Again, codes with lower human inter-rater reliability were the ones on which the two agents disagreed most.}
 \rev{Second, we undertake a novel study of codebook complexity in relation to agent disagreement. We find that agents \rev{disagreed} more on codes whose definitions \rev{describe more than one indicator}.}
 Third, we test whether an agent\rev{, Qwen 2.5 (14B),} can improve a codebook through disagreement-guided revision. In this experiment, agents coded the data again based on the refined codebook. We then compared those codes with human labels. Revision \rev{did} not reliably improve agreement across three disagreement signals (label disagreement, semantic reasoning distance, and data ambiguity). \rev{From a minimal codebook, the first revision raised agreement with human coders, but later rounds did not reliably raise it further.}
 Notably, \rev{with a frontier model pair, GPT-5.5 and Claude Haiku 4.5,} agreement remained below baseline after every revision, potentially due to less disagreement between those models.
 \rev{In addition to novel measures and mechanisms for automated construct refinement during qualitative coding, we contribute renewed evidence that agent disagreement can guide which codes humans find hard to apply. Accordingly, we suggest a hybrid workflow in which agents flag ambiguous codes and humans revise them.}
}}

\begin{document}

\flushbottom

\maketitle

\thispagestyle{fancy}

\section{Introduction and Related Work}
\addcontentsline{toc}{section}{Introduction}

\textcolor{blue}{Qualitative evidence can capture aspects of learning that numerical indicators may miss. Within learning analytics (LA), researchers code tutoring transcripts, think-aloud protocols, classroom dialogue, and student reflections before they can count them, compare them or train detectors on them \parencite{CHEM_CODEBOOK}. In deductive coding, researchers employ a predetermined codebook in order to decide which labels are aligned with each instance, and researchers can evaluate how consistently human coders apply a codebook by measuring inter-rater reliability \rev{\parencite{richards_practical_2017}}.
}
\textcolor{blue}{Two or more trained coders apply the codebook independently, compare their assignments, discuss the cases where they differ, and resolve them before anyone uses the labels. Coders refine the codebook during that discussion, but discussion does not scale as learner data grows in volume and variety. Prior work has automated parts of this loop in three ways. Supervised classifiers apply an existing codebook to new text, but need substantial human-labeled training data \parencite{osakwe2022towards}. \rev{Detectors select the cases a researcher should review} \parencite{baker2024detector}.
 \rev{Large language models (LLMs) now code data without task-specific training \parencite{li2026llms} and propose or refine codes.}
 \rev{LLMs have also been used to create codebooks.}
 \textcite{barany2024chatgpt} found that hybrid workflows, in which ChatGPT was used for either code generation or refinement, but not both, produced codebooks that human coders applied more reliably than fully manual or fully automated approaches. \rev{\textcite{dai2023llm} had researchers build a codebook for thematic analysis together with GPT-3.5. Agreement between the LLM and a human coder was close to the agreement between human coders, and the analysis took less time. In CollabCoder, an LLM suggests codes during independent coding, and the system then shows where the coders disagree to help them reach consensus before they build the codebook \parencite{gao2024collabcoder}.}
 \rev{In all of these studies, a human reviews each change to the codebook} \parencite{barany2024chatgpt}.
}

\textcolor{blue}{A different line uses multi-agent systems, in which specialized agents code, review, or adjudicate and reach consensus through discussion \parencite{simon2025comparing}. \textcite{borchers2025temperature} found that such systems add little coding accuracy over a single agent and argued that their value lies in exposing ambiguity and guiding codebook revision rather than producing better labels. \textcite{Tajik2026Disagreement} built on this by embedding each agent's LLM reasoning, measuring the distance between the embeddings, and finding that the codes where the reasoning diverged most were the codes on which human coders had shown the lowest reliability.
 This work leaves two gaps. \rev{The evidence comes from one dataset, so we do not know whether the relationship holds beyond it. Also, the work shows which definitions lead to disagreement, and human coders made the revisions.}
 \rev{Teams revise a codebook before they code a full dataset, when they have few labels or none, so a method that needs labels to revise would not be of any help at that stage.}
}

\textcolor{blue}{A codebook is a set of codes, each with a written definition that tells a coder what counts as an instance. \rev{Definitions differ in how specific they are about which cases belong to a code.}
 \rev{\textcite{Tajik2026Disagreement} found that agent disagreement varied by code. They also found that cases where agents reasoned alike but labeled differently suggested unclear codes which overlapped with other codes.}
 \rev{They did not say what in the definition text makes a code unclear.}
 \textcite{liu2025qualitative} found GPT-4 reliable on concrete, clearly defined constructs and less so on ones that need interpretation, and \textcite{wei2026scaffolding} showed that adding inclusion and exclusion criteria to high-inference codes, those that require inferring something the text does not state, improved model and human alignment. \rev{Both studies link the problem to how a code is defined, and in both, the human coders who had seen the data and the labels made the required changes.}
 \rev{One possible reason for an unclear code is that its definition asks the coder to look for two things simultaneously.}
 If that holds, how a definition is written should predict where coders disagree. \rev{Neither study asks whether this problem can be identified and dealt with using only the codebook text and the agents' own disagreement, before any human labels exist.}
 RQ2 and RQ3 test this.} \textcolor{blue}{We ask three research questions.}

\textbf{RQ1.} How does disagreement between LLM agents relate to human inter-rater reliability, including a second context?

\textbf{RQ2.} What features of codebook definitions are associated with disagreement between LLM agents?

\textbf{RQ3.} Does codebook revision guided by agent disagreement improve agreement with human coders?

\textcolor{blue}{This paper makes three contributions. \rev{First, the relationship between agent disagreement and human coding difficulty replicated in a second dataset from a different tutoring setting. It held within each dataset, and it became much weaker when we pooled the datasets without standardization.}
 Second, we give codebook developers a diagnostic they can apply before the first coding pass, the number of distinct indicators a definition describes, which researchers can count directly from the codebook definitions. Third, across three disagreement signals, two starting codebooks, repeated runs and two model pairs, disagreement-guided revision \rev{did} not reliably improve agreement with human coders, \rev{and when one of the intermediate rounds reached higher agreement, we needed the human labels to find which one.}
} \rev{We describe the datasets and methods in Section 2. After that, we report the results for each research question in Section 3. In Section 4, we discuss the results and their implications for learning analytics, along with the limitations and future work.}

\section{Methods}
\subsection{Datasets}

\textcolor{blue}{We study two human-coded datasets from different tutoring contexts. The first contains 666 student utterances from \rev{ten} university students, labeled with four self-regulated learning codes: Processing Information, Planning, Enacting, and Realizing Errors \parencite{CHEM_CODEBOOK}. \rev{The students thought aloud while solving stoichiometry problems in intelligent tutoring systems during sessions of 45 to 60 minutes. The data are} publicly available from the PSLC DataShop as dataset 5371 \parencite{datashop5371}. The second dataset comprises 337 tutor utterances\rev{, labeled with eight dialogue codes,} from 60-minute virtual Algebra I sessions \rev{in which trained human tutors taught small groups of} ninth-grade students at high-poverty urban schools in the northeastern United States \rev{\parencite{barany2024chatgpt}}.
 Both use utterance-level binary multi-label coding with two trained annotators. \rev{The datasets differ in subject (chemistry and algebra), speaker (students and tutors), setting (intelligent tutoring systems and human tutoring), and codes (self-regulated learning and tutor dialogue), so we report results by dataset when the findings differ.} \rev{This is a secondary analysis of existing de-identified data, so no additional ethics review was required. The original studies describe their consent and privacy procedures \parencite{CHEM_CODEBOOK,barany2024chatgpt}.}
}

\textcolor{blue}{For each code, we use the human inter-rater reliability (Cohen's $\kappa$) reported \rev{by \textcite{CHEM_CODEBOOK} and \textcite{barany2024chatgpt}}, listed in Table~\ref{tab:results}. \rev{ITS think-aloud} reliability was established on 162 double-coded utterances \parencite{CHEM_CODEBOOK}. \rev{Human tutoring reliability values are the second-round values in \textcite{barany2024chatgpt}, where two coders independently coded a 150-line transcript. That study also reports reliability for Technical or Logistics ($\kappa = .66$) and Time Management ($\kappa = .72$), which is why we use both codes in RQ1 and RQ2. We obtained their agent disagreement rates from an earlier coding run that covered all eight human tutoring codes.
}}

\subsection{Multi-agent coding}
\rev{We code each utterance independently with two LLM agents of comparable size from different model families, Qwen 2.5 (7B) and Llama 3.1 (8B). Both are open-weight, which allows for local data processing. We use two families because, in a pilot on the ITS think-aloud data, two Qwen 2.5 7B instances disagreed on only 5.5\% to 16\% of utterances per code, against 13.5\% to 36\% for Qwen and Llama, providing less variation in disagreement. Our system adapts the multi-agent coding workflow of \textcite{Tajik2026Disagreement}. We keep the two coding agents and remove the dialogue and consensus steps, so the coders never see each other's output and disagreement stays visible. For revision, we add a reviser that reads the contested cases and rewrites the shared codebook, and both coders then apply the new codebook. Each agent receives the codebook and one utterance and returns a binary judgment for every code with a short explanation of its reasoning. Following prior work on how sampling temperature affects agreement between coding agents \parencite{borchers2025temperature}, we hold temperature at 0.4 for both agents.}

\subsection{Disagreement and reasoning measures}
\rev{For each code, we define the agent disagreement rate as the proportion of utterances for which the two agents assign different binary labels. A disagreement rate can be low simply because a code is seldom applied and both agents mark it as absent, so we also report each code's base rate and recompute agent agreement with Gwet's AC1, a chance-corrected coefficient robust to prevalence. Following \textcite{Tajik2026Disagreement}, we also treat each agent's LLM reasoning, the explanation it gives for its labels, as data. We embed this reasoning with all-MiniLM-L6-v2, and reasoning distance on an utterance is the cosine distance between the two agents' embeddings. A code's reasoning distance is the mean over the utterances where the agents' labels differed. For RQ1, we use Spearman and Pearson correlations between per-code human $\kappa$ and both measures, within each dataset and across the pooled datasets. Because the datasets differ in overall disagreement, we standardize $\kappa$ and disagreement within each dataset before pooling and also report the unstandardized pooled correlation. We bootstrap each disagreement rate over utterances (2{,}000 resamples) for a 95\% confidence interval. Because our parser records an unreadable output as assigning no codes, we check for parse failures. In a sample of 100 ITS think-aloud utterances, we find none for Qwen and one for Llama. For the human tutoring dataset, we inspect all outputs with no assigned codes (157 for Qwen and 50 for Llama), and in each case the agent's reasoning explains why none of the codes applied. Code for the agents, the reviser, and all analyses is at \url{https://github.com/lapslab/disagreement-trace-tool}.}

\subsection{Codebook revision from model disagreement (RQ3)}

\textcolor{blue}{\rev{RQ3 asks whether revision guided by agent disagreement improves agreement with human coders.} \rev{Each round of coding is deductive, applying a fixed set of codes, but the definitions are rewritten from the data across rounds, so the procedure also has an inductive part.}
 \rev{It automates the loop human coding teams follow, in which disagreement points to an ambiguous definition to refine. Here, two coding agents code the data independently, and a third agent, the reviser, edits the code definitions.}
 It sees contested and uncontested cases and makes the smallest edits to the definitions that would resolve the contested ones.}%

\begin{figure}[!htb]
\centering
\includegraphics[width=.75\linewidth]{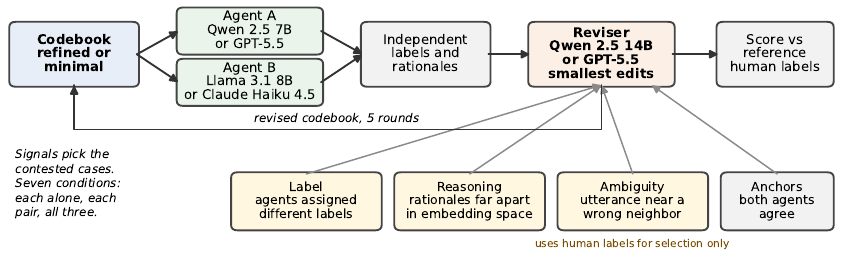}
\caption{\textcolor{blue}{The coding and revision loop. Two agents code every utterance independently from the current codebook. Three signals pick the contested cases, combined into seven conditions, and the reviser rewrites the codebook from those cases plus anchor cases where both agents agreed. We apply the revised codebook again and score it against reference human labels.}}
\label{fig:flow}
\end{figure}

\textcolor{blue}{Two design choices follow from the research question. First, the reviser is never shown the human labels. \rev{If the reviser could see the human labels, it could fit the definitions to those labels, and then agreement with human coders would no longer test this question.}
 Second, the conditions differ in which contested cases the reviser is shown. A case can be identified as contested in three ways, which we call signals (Figure~\ref{fig:flow}). The label signal picks utterances where the two agents assigned different labels for a code. The reasoning signal picks the utterances \rev{where the two agents' reasoning is} furthest apart in embedding space. The ambiguity signal picks utterances that a human labeled with a code but whose nearest neighbors in embedding space lack it. It is not obvious which of these, or which combination, is the right input to revision. The seven conditions run every single signal, every pair, and all three together, so that the contrast between them tests whether the choice of signal matters. Two starting codebooks test whether the amount of room to improve matters, and repeated runs with different random seeds test whether any improvement is stable.} \textcolor{blue}{Concretely, agent A is Qwen 2.5 (7B), agent B is Llama 3.1 (8B), and the reviser is Qwen 2.5 (14B).} \textcolor{blue}{\rev{We selected a larger reviser after a pilot in which a 7B reviser produced definitions that caused one code to stop being applied.}
} We run five revision rounds on the \rev{human tutoring} dataset, using the six codes from the main coding run. We added Technical or Logistics and Time Management to RQ1 and RQ2 only after these experiments, once we found their reliability values in \textcite{barany2024chatgpt}. \textcolor{blue}{We also repeat the condition combining all three signals with a frontier pair, GPT-5.5 as agent A and reviser and Claude Haiku 4.5 as agent B, at the same temperature and over three seeds, to test whether more capable models revise better.}

\textcolor{blue}{\rev{Only the ambiguity signal uses the human labels,} and only to choose which cases the reviser sees.
 \rev{Each round it receives the signal cases for that condition plus anchor cases, up to five per code, where both agents applied the same code, so that the reviser can see what an ordinary example of each code looks like.}
 Without anchors, early runs reshaped definitions around unusual cases until some codes stopped being applied. \rev{When a condition combines signals, we pool the cases each picks and cap every condition at about 202 cases, the size of the smallest eligible set, so the conditions differ only in which cases the reviser sees.}
 After each round we re-code every utterance with agent A, score it against the reference human labels, and pass the codebook on.}

\rev{We run revision from two starting codebooks. The refined codebook has the full multi-sentence definitions already developed for these codes and leaves little room to improve. The minimal codebook has a one-line task description and the six code names with no definitions, as in \textcite{zambrano2026data}, and begins with lower agreement with the human labels. The reviser edits definitions but does not add codes, since new codes would have no human labels to score against. For RQ3, we score agreement with the human labels using Cohen's $\kappa$, per code and pooled across all coding decisions, with accuracy as a secondary measure. Because agreement can move by chance from run to run, we test each change, from the starting codebook to the final round and to the best round, with a bootstrap (2{,}000 resamples of the utterances, giving a 95\% confidence interval for the change in $\kappa$) and a permutation test (2{,}000 shuffles, two-sided $p$). To gauge stability, we re-run the condition combining all three signals from the minimal codebook with three random seeds.}

\section{Results}

\subsection{Disagreement tracks human inter-rater reliability (RQ1)}
Within each dataset, the codes that were harder for humans to code reliably were also the codes on which the two models disagreed most. 
The rank correlation between per-code $\kappa$ and the disagreement rate was
$-.80$ for the \rev{ITS think-aloud} codes and \rev{$-.57$} for the \rev{human tutoring} codes. Pooling all \rev{12} codes after within-dataset standardization, the relationship was strong and statistically significant on the rank correlation (Spearman \rev{$r = -.68$, $p = .016$}), with the product-moment correlation in the same direction but marginal (Pearson \rev{$r = -.53$, $p = .077$}).
\rev{When we pooled the unstandardized raw rates, the correlation was close to zero (Spearman $r = .10$). This reflected different mean disagreement (.24 in ITS think-aloud and .10 in human tutoring) in the two datasets (Table~\ref{tab:results}).}
 \rev{Each code's disagreement rate summarizes 666 coding decisions in ITS think-aloud and 337 in human tutoring, and Table~\ref{tab:results} gives its 95\% confidence interval. The correlations within each dataset ($-.80$ and $-.57$) use the raw values. When we left out any one of the 12 codes, the pooled Spearman correlation ranged from $-.77$ to $-.63$ (all $p < .05$).} \rev{At the level of single coding decisions, separate mixed-effects logistic regressions for the two agents over the 4{,}686 decisions for the ten codes from the main coding run, with random intercepts for utterance and code, found that each agent was less likely to match the human label when the two agents disagreed (both $p < .001$).}

\textcolor{blue}{Because a raw disagreement rate can be depressed for codes that are seldom applied, we checked the relationship against a chance-corrected measure. Recomputing agent agreement as Gwet's AC1 \rev{preserved} the relationship. Codes with lower human $\kappa$ \rev{showed} lower agent agreement (pooled after within-dataset standardization, Spearman \rev{$r = .63$, $p = .027$}; Pearson \rev{$r = .51$, $p = .087$}). The sign reverses because AC1 measures agreement where the disagreement rate measures its complement. \rev{There was no significant association when the agent agreement was measured with Cohen's $\kappa$ ($r = .21$, $p = .505$). The agreement expected by chance is high for a rare code, so Cohen's $\kappa$ can be low even when the agents agree on almost every utterance. The agents agreed on 96\% of utterances for Greeting, with Cohen's $\kappa$ at .24 and AC1 at .96.}
}

\begin{table}[hbt]
\caption{Per-code human inter-rater reliability (Cohen's $\kappa$) and disagreement rate between the two LLM agents, with 95\% bootstrap confidence intervals. Codes are sorted by human $\kappa$ within each dataset, lowest reliability first. Human-coded $n$ is the number of utterances the human coders labeled with the code, and base rate is the share of utterances the two agents labeled with the code, averaged over the two agents. The last two rows give each definition's length in words and number of indicators (RQ2).} 
\centering
\small
\setlength{\tabcolsep}{3pt}
\resizebox{\textwidth}{!}{%
\begin{tabular}{lcccccccccccc}
\toprule
& \multicolumn{4}{c}{\rev{ITS think-aloud (chemistry)}} & \multicolumn{8}{c}{\rev{Human tutoring (algebra)}} \\
\cmidrule(lr){2-5}\cmidrule(lr){6-13}
& Enact & Proc. & Plan & Error & Und./Eng. & Guid.\ FB & Instr. & Align & \rev{Tech.} & \rev{Time} & Encour. & Greet \\
\midrule
Human $\kappa$ & .77 & .78 & .90 & 1.00 & .60 & .66 & .66 & .66 & \rev{.66} & \rev{.72} & .80 & .85 \\
\rev{Human-coded $n$} & \rev{146} & \rev{100} & \rev{77} & \rev{38} & \rev{74} & \rev{29} & \rev{85} & \rev{13} & \rev{11} & \rev{4} & \rev{14} & \rev{6} \\
Base rate      & .24 & .35 & .19 & .15 & .15 & .25 & .23 & .08 & \rev{.03} & \rev{.01} & .05 & .02 \\
Disagreement   & .27 & .38 & .18 & .13 & .12 & .40 & .12 & .07 & \rev{.01} & \rev{.01} & .06 & .04 \\
95\% CI        & [.24,\,.31] & [.34,\,.41] & [.15,\,.21] & [.11,\,.16] & [.09,\,.16] & [.35,\,.45] & [.09,\,.16] & [.04,\,.09] & \rev{[.00,\,.03]} & \rev{[.00,\,.02]} & [.04,\,.09] & [.02,\,.06] \\
AC1            & .57 & .31 & .74 & .82 & .83 & .36 & .81 & .92 & \rev{.98} & \rev{.99} & .93 & .96 \\
\midrule
Words          & 31 & 31 & 18 & 26 & 10 & 25 & 11 & 30 & 12 & 16 & 12 & 24 \\
Indicators     & 2 & 2 & 1 & 1 & 1 & 2 & 1 & 1 & 1 & 1 & 1 & 1 \\
\bottomrule
\end{tabular}}
\label{tab:results}
\end{table}

\textcolor{blue}{\rev{For the ten codes from the main coding run, reasoning distance, the measure \textcite{Tajik2026Disagreement} introduced, was not significantly related to human $\kappa$ ($r = -.17$, $p = .647$).}
 \rev{We defined it per utterance, and it was nearly constant across codes within a dataset. So it helped to identify utterances where the agents disagreed, but its averages were too similar across codes to rank them.}
 \rev{In a comparison between utterances where the two agents disagreed on at least one code and utterances where they agreed on all codes, reasoning distance was higher when the agents disagreed, in both ITS think-aloud (.43 vs.\ .41, $n = 448$ and 218, Welch's $t$-test $p = .012$, $d = .21$) and human tutoring (.43 vs.\ .37, $n = 203$ and 134, $p < .001$, $d = .50$).}}

\subsection{What makes a code hard: definition complexity (RQ2)}
For each code, we measured two properties of its definition in the codebook: its length in words, and whether the definition describes one indicator or several. An indicator is a distinct \rev{behavior} the coder must look for in an utterance to apply the code, and we counted the distinct indicators a definition describes (Processing describes two, reading and comprehending, while Greeting describes one). Two authors independently counted \rev{the indicators in each definition} and agreed on nine of the 12 definitions ($\kappa = .52$). They disagreed on Planning, Technical or Logistics, and Time Management, and resolved each count to one because each definition identifies a single indicator. The results were consistent \rev{whether Planning counted as one indicator or two}. \rev{We correlated each property with the agent disagreement rate within each dataset. We also pooled the 12 codes from the two datasets after standardizing the values within each dataset.}

\textcolor{blue}{Definition length was only weakly related to disagreement (pooled, standardized Spearman $r = .31$, \rev{$p = .334$}; Pearson $r = .41$, \rev{$p = .185$}). \rev{Across the 12 codes, definitions that described more indicators were associated with higher agent disagreement.}
 In the pooled, standardized set the relationship was strong (Spearman $r = .82$, $p = .001$; Pearson $r = .93$, $p < .001$; $n = 12$ codes). Within each dataset the correlations were \rev{positive and strong}. Only the Pearson correlation for \rev{human tutoring} was statistically significant (\rev{ITS think-aloud} Pearson $r = .90$, \rev{$p = .099$}, Spearman $r = .89$, \rev{$p = .106$}; \rev{human tutoring} Pearson $r = .94$, $p = .001$, Spearman $r = .58$, \rev{$p = .131$}; Table~\ref{tab:results}).} \rev{In the pooled analysis, the association between indicator count and disagreement remained strong after controlling separately for each code's base rate (partial Pearson $r = .93$, $p < .001$) and definition length (partial Pearson $r = .92$, $p < .001$). Codes with more indicators also showed lower agent agreement as measured by AC1 (Spearman $r = -.79$, $p = .002$).}

\subsection{\rev{Codebook revision (RQ3)}}
\rev{When we started from the existing refined codebook, agreement between agent A and the human labels did not follow one consistent pattern across rounds in the seven conditions. Every condition reached its highest $\kappa$ at an intermediate round, but the round differed between conditions. The final round almost never had higher $\kappa$ than the start, and the highest value was reliably above the starting $\kappa$ in only some conditions. Of the three signals used on their own, only reasoning reached a reliable peak ($\kappa$ from .55 to .66 at round 3, $p = .002$), and it fell back to .53 by round 5. Two conditions, the label signal alone and label combined with ambiguity, ended reliably worse than they started. The all-three condition showed a gain on one seed (.57 to .65, $p = .012$) that did not hold on a second (.54 to .53, $p = .660$). Across all 42 condition-rounds, pooled $\kappa$ was strongly correlated with the $\kappa$ of a single code, Understanding/Engagement-Tutor ($r = .84$, $p < .001$), the broadest code and the least reliable for humans.}

\begin{figure}[!htb]
\centering 
\includegraphics[width=.8\linewidth]{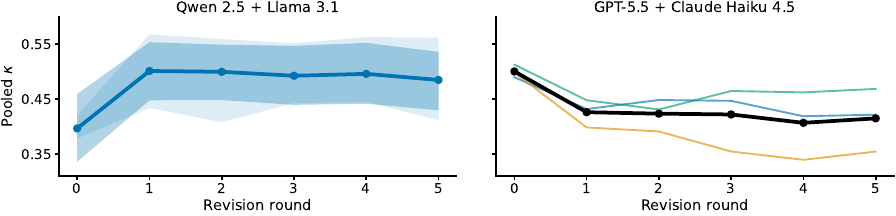}
\caption{\textcolor{blue}{Pooled $\kappa$ across revision rounds for the all-three condition from the minimal codebook, three runs each. \rev{Left: Qwen 2.5 and Llama 3.1, mean with bootstrapped 95\% confidence interval (dark band) and range across runs (light band). Agreement rose once and then stayed flat. Right: GPT-5.5 and Claude Haiku 4.5, runs in color and mean in black. Agreement remained below baseline after every revision.}
}}
\label{fig:trajectories}
\end{figure}

\textcolor{blue}{\rev{Starting from the minimal codebook, we ran the condition combining all three signals three times }
with different seeds (Figure~\ref{fig:trajectories}, left). Averaged across runs, pooled \rev{Cohen's} $\kappa$ \rev{rose} from .40 at round 0 to .50 after the first revision and then \rev{stayed between .49 and .50}. \rev{In every round, the difference between runs was about as large as the difference between rounds, so the changes after the first revision may be due to chance.}
 \rev{In every run, the highest $\kappa$ was above the $\kappa$ at round 0 (+.14, +.18, and +.18, all $p < .001$), but it came at a different round in each run (rounds 4, 1, and 5).} \rev{For example, in one run the reviser rewrote the Understanding/Engagement-Tutor definition in every round. With the code name alone, agent A's $\kappa$ with the human labels on this code was .22. With the first definition, ``Promoting comprehension and engagement through questioning or summarizing,'' $\kappa$ was .51, and with the second it was .70. The third definition required questions that make learners explain their reasoning, and $\kappa$ fell to .57. The fourth dropped that requirement, and $\kappa$ rose to .74. In round 5, $\kappa$ fell to .49.}}

\textcolor{blue}{\rev{}
 \rev{We tested a stopping rule that needs no human labels, stopping when the codebook stops changing, by embedding each round's codebook and measuring its similarity to the previous one.}
 The round of least change never coincided with the round of highest $\kappa$ in any of the ten runs, and how much the codebook changed was unrelated to how much agreement changed ($r = .14$, \rev{$p = .322$}).}

\rev{To test whether a more capable pair would revise more successfully, we repeated the condition combining all three signals, starting from the minimal codebook, with GPT-5.5 and Claude Haiku 4.5 over three runs (Figure~\ref{fig:trajectories}, right). In all three runs, the best round was round 0, the bare code names. Mean $\kappa$ between agent A and the human labels fell from .50 to .43 after the first revision and stayed below the start at every later round, with net changes of $-.04$, $-.07$, and $-.14$. The stronger pair differed from the smaller one in two ways. When both pairs coded with the refined codebook, before any revision, inter-agent $\kappa$ was .76 for the stronger pair against .41 for the smaller one, and contested cases were 105 against 203. The stronger pair also reached .50 from bare code names, against .40 for the smaller pair. One possible reason for the lower agreement with the human labels is that the revised definitions did not overlap with one another, while the categories in the human codebook did overlap.}

\section{Discussion}

\rev{The first research question asked how disagreement between agents relates to human inter-rater reliability. In both datasets, codes with higher agent disagreement tended to have lower human inter-rater reliability. This extends \textcite{Tajik2026Disagreement}, whose evidence came from one dataset, to a second dataset that differs in subject, who speaks, and what the codes describe. Mean disagreement differed between the two datasets, so the disagreement rate is best used to compare codes within one project, and rates from different projects should be compared with care. Before human coding starts, two agents can rank the codes by how hard they are expected to be, so the team can choose which codes to discuss first. This applies the logic of detector-driven case selection \parencite{baker2024detector} to the selection of codes for review. The second research question asked which features of a definition are associated with disagreement. Definitions that describe more than one indicator had the highest disagreement, and definition length was only weakly associated with higher disagreement. In the agents' LLM reasoning on contested cases, most disagreements were about which of two codes fit, and only a few were about which indicator in one definition fit. Unlike the rated construct properties of \textcite{liu2025qualitative}, counting indicators needs only the definition text, so a team can apply it while the codebook is still a draft. The third research question asked whether disagreement-guided revision improves agreement with human coders. From the minimal codebook, agreement rose when the first revision turned the six code names into written definitions, and mean agreement stayed about the same after later revisions (Section~3.3). This matches \textcite{borchers2025temperature}, where changes to a multi-agent system changed agent behavior without changing accuracy. The outcome with the frontier pair suggests that this limit may come from how the method is designed. The two frontier agents agreed more often, so the reviser may have received fewer cases where they disagreed. They also agreed more with the human labels from the code names alone, so revision may have had less room to raise agreement. The method also cannot tell when to stop. In most revision runs, an intermediate codebook yielded higher agreement with the original human labels, but the round varied by run, and we could identify it only with the reference human labels. In prior work on LLM-assisted codebook development, a human reviews each change to the codebook and can decide when to stop \parencite{barany2024chatgpt, zambrano2026data, dai2023llm}. Human coders stop once they have discussed and resolved their disagreements, and an automated version would need a similar way to judge when that has happened. Agreement with labels made with the original codebook measures only one part of the quality of a revised codebook. A revision can make a code clearer and still agree less with those labels, which may have happened with the frontier models (Section~3.3). Future work could have humans code the data again with the revised codebook and measure agreement under the revised definitions.}

\subsection{\textcolor{blue}{Implications for learning analytics}}

\textcolor{blue}{\rev{Our results suggest that agent disagreement helps find contested codes, but disagreement-guided revision did not reliably improve agreement with human labels, and even the frontier model pair did not improve it.}
 \rev{We therefore recommend a hybrid workflow. Agents rank the codes on the basis of how hard they are likely to be to code and flag the cases on which they disagree. Humans make a decision on whether a proposed definition is better and when to stop. \rev{\textcite{he2026experts} also used disagreement among LLMs to target expert input when an LLM revises a codebook for tutoring transcripts. As in our study, revision by an LLM without expert input did not consistently improve agreement with expert labels. We add evidence on how disagreement relates to human inter-rater reliability and to how each definition is written.} The next steps can test this workflow with human coders.}
 \rev{Qualitative codebooks are used to create the detectors and analytics that decide when a student gets support.}
 Unreliable human coding introduces label noise into training data for detectors. \rev{Identifying these codes early could help teams build more reliable detectors and interventions that respond to the behavior they target.}
 \textcite{borchers2025temperature} proposed reframing multi-agent LLMs as provocateurs that surface tensions in a coding scheme. Our results support that reframing, but only for diagnosis. \rev{Because a single run can show a gain that disappears with a second seed, we recommend reporting results from several runs for this kind of workflow.}
}

\subsection{\textcolor{blue}{Limitations and future work}}

\textcolor{blue}{\rev{We use two datasets with 12 codes, and therefore the code-level correlations rest on few observations.}
 The indicator counts rest on a one-line rule and 12 definitions. \rev{Of these, three definitions describe two indicators, while the other nine describe just one.} The models in our primary experiments are open-weight and moderate in size, and the frontier pair's second agent is a fast-tier model because every frontier-tier alternative either deprecates temperature control or cannot disable hidden reasoning. The reviser and the scored agent share a model family, so the reviser could favor that agent \parencite{panickssery2024llm}. \rev{We changed both coders and the reviser at the same time in the frontier-model condition, so the result is for these models together. The high agreement between these two models may also come partly from similar training. Also, we treat the tests across the 42 condition-rounds as exploratory, with no correction for multiple comparisons.} Our procedure refines existing codes but does not propose new ones. \rev{Future work could compare revision with a run that uses no disagreement signal and with a run using a reviser from another model family. Also, it could find a rule for when to stop, based on how disagreements are resolved. Other next steps are to have the reviser suggest each change and a human coder approve it before the coding agents use it, to have the reviser first judge which agent's label fits the definition and then revise toward it, to use larger groups of different agents, and to test whether letting the agents discuss before we measure disagreement actually changes the signal.}
}

\section{Conclusion}

\textcolor{blue}{This study offers novel methodological contributions to qualitative coding. We introduced a measure of code definition complexity by counting  distinct indicators described in each definition. Agents disagreed more often on codes with two indicators than on codes with one. We also examined an automated codebook revision procedure that selected cases based on disagreement between the agents’ labels, differences in their reasoning, and potential ambiguity in the data. Starting from a minimal codebook, Qwen agreed more with human labels after the first revision, but there was little further improvement in later rounds. Conversely, in the experiment with GPT-5.5 and Claude Haiku 4.5, GPT-5.5’s agreement with human labels was below baseline after each revision. Across datasets, codes with higher agent disagreement had lower human inter-rater reliability. Our findings suggest a hybrid workflow that uses disagreement between agents to flag cases for human review and to help human coders prioritize which definitions to revise.
}

\phantomsection

\section*{Acknowledgments}
\addcontentsline{toc}{section}{Acknowledgments}
We thank the Penn Center for Learning Analytics (especially Amanda Barany, Xiner Liu, and Nidhi Nasiar) and Saga Education for support in data and codebook curation.

\section*{Declaration of AI Tool Usage During Manuscript Preparation}
\addcontentsline{toc}{section}{Declaration of AI Tool Usage During Manuscript Preparation}
During the preparation of this manuscript, the authors used Claude Opus 5.5 to support writing, editing, and creating figures. The authors reviewed and revised all AI-generated content and take full responsibility for the manuscript.

\phantomsection

\printbibliography

\end{document}